\documentclass[conference]{IEEEtran}
\IEEEoverridecommandlockouts

\usepackage{cite}
\usepackage{amsmath,amssymb}
\usepackage{graphicx}
\usepackage{xcolor}
\usepackage{booktabs}
\usepackage{multirow}
\usepackage{array}
\usepackage{adjustbox}
\usepackage[protrusion=false]{microtype}
\usepackage{xspace}
\usepackage{url}

\graphicspath{{figs/}{generated/}}

\newcommand{\tbd}[1]{\textcolor{red}{\textbf{[TBD:} #1\textbf{]}}}

\newcommand{\tabletbd}[2][2em]{\begin{tabular}{@{}c@{}}\toprule \parbox[c][#1][c]{0.95\linewidth}{\centering\tbd{#2}} \\ \bottomrule\end{tabular}}
\newcommand{\phfig}[2]{\fbox{\parbox[c][#1][c]{\dimexpr\linewidth-2\fboxsep-2\fboxrule\relax}{\centering\tbd{FIGURE #2}}}}

\IfFileExists{generated/config_macros.tex}{
\newcommand{\NetParams}{1.56M}   
\newcommand{\Cpuct}{1.5}   
\newcommand{\DirAlpha}{0.3}   
\newcommand{\DirMix}{25}   
\newcommand{\SampleMoves}{eight}   
\newcommand{\SoftMinVisits}{eight}   
\newcommand{\OptSteps}{100}   
\newcommand{\OptBatch}{512}   
\newcommand{\WeightDecay}{10^{-4}}   
\newcommand{\GradClip}{1.0}   
\newcommand{\ReanSims}{2,048}   
\newcommand{\ReanFraction}{25}   
\newcommand{\ReanMargin}{0.3}   
\newcommand{\PretrainPositions}{4M}   
\newcommand{\PretrainHoldout}{2}   
\newcommand{\EloPriorSd}{400}   
\newcommand{\LegacyGamesFull}{102,400}   
\newcommand{\LegacySegments}{six}   
\newcommand{\SaveEvery}{50}   
\newcommand{\SoftMargin}{0.2}   
\newcommand{\SoftFloor}{0.2}   
\newcommand{\LrFirstHorizon}{3,000}   
\newcommand{\SegOneWorkers}{ten}   
\newcommand{\SegTwoWorkers}{16}   
\newcommand{\ValueLossMidIter}{3,500}   
\newcommand{\HostCpu}{Intel Core i9-13900K}   
\newcommand{\HostGpu}{NVIDIA RTX 4090}   
\newcommand{\HostGpuMem}{24}   
\newcommand{\TrainSims}{512}
\newcommand{\TrainLeafBatch}{64}
\newcommand{\GamesPerIter}{16}
\newcommand{\ReplaySize}{200K}
\newcommand{\LrStart}{10^{-3}}
\newcommand{\LrResume}{7.11\times10^{-4}}
\newcommand{\LrEnd}{10^{-5}}

\newcommand{\SegOneIters}{1,090}
\newcommand{\PretrainGames}{150K}

\newcommand{\PretrainPositionsAll}{5.96M}

\newcommand{\PretrainDepthLo}{4}
\newcommand{\PretrainDepthHi}{6}
\newcommand{\PretrainEpochs}{four}

\newcommand{\EvalSims}{512}
\newcommand{\EvalLeafBatch}{16}
\newcommand{\GamesPerMatch}{20}
\newcommand{\PairsPerMatch}{ten}

\newcommand{\ABNodeCap}{50M}
\newcommand{\OpenSpielSims}{100}
\newcommand{\UtttaiSims}{128}
\newcommand{\SweepDepth}{10}
\newcommand{\BootstrapResamples}{10,000}
\newcommand{\EloAnchor}{1500}

\newcommand{\PopNodesLo}{100K}
\newcommand{\PopNodesHi}{500K}

\newcommand{\NEntrants}{thirteen}
\newcommand{\BudgetLow}{512}
\newcommand{\BudgetMid}{1,024}
\newcommand{\BudgetHigh}{2,000}
}{}
\IfFileExists{generated/macros.tex}{
\newcommand{\TrainIters}{6,000}
\newcommand{\TrainGames}{96,000}
\newcommand{\SegOneHours}{29.7}
\newcommand{\SegTwoHours}{19.7}
\newcommand{\TrainHours}{49.4}
\newcommand{\TrainHoursRound}{49}
\newcommand{\SegOneMedianSec}{96.6}
\newcommand{\SegTwoMedianSec}{14.4}

\newcommand{\SegOneOptSec}{17.5}
\newcommand{\SegTwoPlaySec}{8.9}
\newcommand{\SegTwoReviewSec}{3.4}
\newcommand{\SegTwoOptSec}{1.0}
\newcommand{\IdleRunHours}{24}
\newcommand{\PretrainGenMinutes}{7}
\newcommand{\PretrainMinutes}{49}
\newcommand{\ReviewRows}{726K}

\newcommand{\ReviewSuspected}{27,245}
\newcommand{\ReviewProven}{six}
\newcommand{\ReviewShareEnd}{17.9}
\newcommand{\ShareSelf}{30.2}
\newcommand{\ShareUtttai}{25.0}
\newcommand{\ShareAlphabeta}{25.0}
\newcommand{\ShareHistory}{14.9}

\newcommand{\PreHoldPolicyFirst}{1.707}
\newcommand{\PreHoldPolicyLast}{1.675}

\newcommand{\PolicyLossStart}{1.68}
\newcommand{\PolicyLossEnd}{1.27}
\newcommand{\ValueLossStart}{0.48}
\newcommand{\ValueLossMid}{0.23}
\newcommand{\ValueLossEnd}{0.37}

\newcommand{\ChampGames}{1,560}
\newcommand{\ChampMinutes}{60}

\newcommand{\EloFinal}{2489}

\newcommand{\OwnFinalScore}{74.0}
\newcommand{\FixedFinalScore}{98.0}

\newcommand{\EloUtttai}{2385}

\newcommand{\OwnUtttaiScore}{60.5}
\newcommand{\FixedUtttaiScore}{98.5}

\newcommand{\EloLegacy}{2382}

\newcommand{\OwnLegacyScore}{61.5}
\newcommand{\FixedLegacyScore}{99.5}
\newcommand{\FirstWinShare}{43.9}
\newcommand{\SecondWinShare}{38.0}
\newcommand{\DrawShare}{18.1}
\newcommand{\SnapMinVsABSix}{87.5}

\newcommand{\EloGapUtttai}{104}
\newcommand{\EloIterOne}{2186}

\newcommand{\EloIterThree}{2306}

\newcommand{\EloStepLast}{168}
\newcommand{\EloPlateauSpread}{23}
\newcommand{\VsUtttaiWDL}{6--10--4}
\newcommand{\VsUtttaiScore}{55.0}
\newcommand{\VsUtttaiCILo}{35.0}
\newcommand{\VsUtttaiCIHi}{75.0}
\newcommand{\VsUtttaiHalfWidth}{20}
\newcommand{\VerdictUtttai}{undetermined}
\newcommand{\VsLegacyWDL}{9--9--2}
\newcommand{\VsLegacyScore}{67.5}
\newcommand{\VsLegacyCILo}{52.5}
\newcommand{\VsLegacyCIHi}{82.5}

\newcommand{\VerdictLegacy}{ahead}

\newcommand{\VsABSixScore}{90.0}
\newcommand{\VsABSixCILo}{77.5}

\newcommand{\VsIterFiveScore}{62.5}

\newcommand{\VerdictIterFive}{undetermined}
\newcommand{\VsLegacyMargin}{2.5}
\newcommand{\IntervalWidthMin}{22.5}
\newcommand{\IntervalWidthMax}{40.0}
\newcommand{\FixedMinScore}{90.0}
\newcommand{\FixedPerfect}{four}
\newcommand{\SweepFinalLow}{85.0}

\newcommand{\SweepLegacyLow}{67.5}

\newcommand{\SweepDiffLow}{+17.5}
\newcommand{\SweepDiffLowCILo}{+2.5}
\newcommand{\SweepDiffLowCIHi}{+32.5}

\newcommand{\BudgetFinalGain}{0.0}
\newcommand{\BudgetFinalGainCILo}{$-$12.5}
\newcommand{\BudgetFinalGainCIHi}{+15.0}
\newcommand{\BudgetLegacyGain}{+22.5}
\newcommand{\BudgetLegacyGainCILo}{+7.5}
\newcommand{\BudgetLegacyGainCIHi}{+40.0}
\newcommand{\ReplayFirstTen}{75.0}
\newcommand{\ReplayShift}{7.5}
\newcommand{\ReplayPairsChanged}{two}
\newcommand{\ReplayDiff}{+10.0}
\newcommand{\ReplayDiffCILo}{$-$7.5}
\newcommand{\ReplayDiffCIHi}{+27.5}
\newcommand{\VerdictSweepReplay}{undetermined}
\newcommand{\ReplayGames}{72}
\newcommand{\ReplayScore}{78.5}

}{}
\IfFileExists{macro_fallbacks.tex}{
\providecommand{\ABNodeCap}{\tbd{ABNodeCap}}
\providecommand{\BootstrapResamples}{\tbd{BootstrapResamples}}
\providecommand{\BudgetFinalGain}{\tbd{BudgetFinalGain}}
\providecommand{\BudgetFinalGainCIHi}{\tbd{BudgetFinalGainCIHi}}
\providecommand{\BudgetFinalGainCILo}{\tbd{BudgetFinalGainCILo}}
\providecommand{\BudgetHigh}{\tbd{BudgetHigh}}
\providecommand{\BudgetLegacyGain}{\tbd{BudgetLegacyGain}}
\providecommand{\BudgetLegacyGainCIHi}{\tbd{BudgetLegacyGainCIHi}}
\providecommand{\BudgetLegacyGainCILo}{\tbd{BudgetLegacyGainCILo}}
\providecommand{\BudgetLow}{\tbd{BudgetLow}}
\providecommand{\BudgetMid}{\tbd{BudgetMid}}
\providecommand{\ChampGames}{\tbd{ChampGames}}
\providecommand{\ChampMinutes}{\tbd{ChampMinutes}}
\providecommand{\Cpuct}{\tbd{Cpuct}}
\providecommand{\DirAlpha}{\tbd{DirAlpha}}
\providecommand{\DirMix}{\tbd{DirMix}}
\providecommand{\DrawShare}{\tbd{DrawShare}}
\providecommand{\EloAnchor}{\tbd{EloAnchor}}
\providecommand{\EloFinal}{\tbd{EloFinal}}

\providecommand{\EloGapUtttai}{\tbd{EloGapUtttai}}

\providecommand{\EloIterOne}{\tbd{EloIterOne}}
\providecommand{\EloIterThree}{\tbd{EloIterThree}}

\providecommand{\EloLegacy}{\tbd{EloLegacy}}

\providecommand{\EloPlateauSpread}{\tbd{EloPlateauSpread}}
\providecommand{\EloPriorSd}{\tbd{EloPriorSd}}
\providecommand{\EloStepLast}{\tbd{EloStepLast}}
\providecommand{\EloUtttai}{\tbd{EloUtttai}}

\providecommand{\EvalLeafBatch}{\tbd{EvalLeafBatch}}
\providecommand{\EvalSims}{\tbd{EvalSims}}
\providecommand{\FirstWinShare}{\tbd{FirstWinShare}}
\providecommand{\FixedFinalScore}{\tbd{FixedFinalScore}}
\providecommand{\FixedLegacyScore}{\tbd{FixedLegacyScore}}
\providecommand{\FixedMinScore}{\tbd{FixedMinScore}}
\providecommand{\FixedPerfect}{\tbd{FixedPerfect}}
\providecommand{\FixedUtttaiScore}{\tbd{FixedUtttaiScore}}
\providecommand{\GamesPerIter}{\tbd{GamesPerIter}}
\providecommand{\GamesPerMatch}{\tbd{GamesPerMatch}}
\providecommand{\GradClip}{\tbd{GradClip}}
\providecommand{\HostCpu}{\tbd{HostCpu}}
\providecommand{\HostGpu}{\tbd{HostGpu}}
\providecommand{\HostGpuMem}{\tbd{HostGpuMem}}
\providecommand{\IdleRunHours}{\tbd{IdleRunHours}}
\providecommand{\IntervalWidthMax}{\tbd{IntervalWidthMax}}
\providecommand{\IntervalWidthMin}{\tbd{IntervalWidthMin}}

\providecommand{\LegacyGamesFull}{\tbd{LegacyGamesFull}}

\providecommand{\LegacySegments}{\tbd{LegacySegments}}
\providecommand{\LrEnd}{\tbd{LrEnd}}
\providecommand{\LrFirstHorizon}{\tbd{LrFirstHorizon}}
\providecommand{\LrResume}{\tbd{LrResume}}
\providecommand{\LrStart}{\tbd{LrStart}}
\providecommand{\NEntrants}{\tbd{NEntrants}}
\providecommand{\NetParams}{\tbd{NetParams}}

\providecommand{\OpenSpielSims}{\tbd{OpenSpielSims}}

\providecommand{\OptBatch}{\tbd{OptBatch}}
\providecommand{\OptSteps}{\tbd{OptSteps}}
\providecommand{\OwnFinalScore}{\tbd{OwnFinalScore}}
\providecommand{\OwnLegacyScore}{\tbd{OwnLegacyScore}}
\providecommand{\OwnUtttaiScore}{\tbd{OwnUtttaiScore}}
\providecommand{\PairsPerMatch}{\tbd{PairsPerMatch}}
\providecommand{\PolicyLossEnd}{\tbd{PolicyLossEnd}}
\providecommand{\PolicyLossStart}{\tbd{PolicyLossStart}}

\providecommand{\PopNodesHi}{\tbd{PopNodesHi}}
\providecommand{\PopNodesLo}{\tbd{PopNodesLo}}
\providecommand{\PreHoldPolicyFirst}{\tbd{PreHoldPolicyFirst}}
\providecommand{\PreHoldPolicyLast}{\tbd{PreHoldPolicyLast}}

\providecommand{\PretrainDepthHi}{\tbd{PretrainDepthHi}}
\providecommand{\PretrainDepthLo}{\tbd{PretrainDepthLo}}
\providecommand{\PretrainEpochs}{\tbd{PretrainEpochs}}
\providecommand{\PretrainGames}{\tbd{PretrainGames}}

\providecommand{\PretrainGenMinutes}{\tbd{PretrainGenMinutes}}
\providecommand{\PretrainHoldout}{\tbd{PretrainHoldout}}

\providecommand{\PretrainMinutes}{\tbd{PretrainMinutes}}
\providecommand{\PretrainPositions}{\tbd{PretrainPositions}}
\providecommand{\PretrainPositionsAll}{\tbd{PretrainPositionsAll}}

\providecommand{\ReanFraction}{\tbd{ReanFraction}}
\providecommand{\ReanMargin}{\tbd{ReanMargin}}
\providecommand{\ReanSims}{\tbd{ReanSims}}

\providecommand{\ReplayDiff}{\tbd{ReplayDiff}}
\providecommand{\ReplayDiffCIHi}{\tbd{ReplayDiffCIHi}}
\providecommand{\ReplayDiffCILo}{\tbd{ReplayDiffCILo}}
\providecommand{\ReplayFirstTen}{\tbd{ReplayFirstTen}}
\providecommand{\ReplayGames}{\tbd{ReplayGames}}
\providecommand{\ReplayPairsChanged}{\tbd{ReplayPairsChanged}}
\providecommand{\ReplayScore}{\tbd{ReplayScore}}
\providecommand{\ReplayShift}{\tbd{ReplayShift}}
\providecommand{\ReplaySize}{\tbd{ReplaySize}}

\providecommand{\ReviewProven}{\tbd{ReviewProven}}
\providecommand{\ReviewRows}{\tbd{ReviewRows}}

\providecommand{\ReviewShareEnd}{\tbd{ReviewShareEnd}}
\providecommand{\ReviewSuspected}{\tbd{ReviewSuspected}}
\providecommand{\SampleMoves}{\tbd{SampleMoves}}
\providecommand{\SaveEvery}{\tbd{SaveEvery}}
\providecommand{\SecondWinShare}{\tbd{SecondWinShare}}
\providecommand{\SegOneHours}{\tbd{SegOneHours}}
\providecommand{\SegOneIters}{\tbd{SegOneIters}}
\providecommand{\SegOneMedianSec}{\tbd{SegOneMedianSec}}
\providecommand{\SegOneOptSec}{\tbd{SegOneOptSec}}

\providecommand{\SegOneWorkers}{\tbd{SegOneWorkers}}
\providecommand{\SegTwoHours}{\tbd{SegTwoHours}}
\providecommand{\SegTwoMedianSec}{\tbd{SegTwoMedianSec}}
\providecommand{\SegTwoOptSec}{\tbd{SegTwoOptSec}}
\providecommand{\SegTwoPlaySec}{\tbd{SegTwoPlaySec}}
\providecommand{\SegTwoReviewSec}{\tbd{SegTwoReviewSec}}
\providecommand{\SegTwoWorkers}{\tbd{SegTwoWorkers}}
\providecommand{\ShareAlphabeta}{\tbd{ShareAlphabeta}}
\providecommand{\ShareHistory}{\tbd{ShareHistory}}
\providecommand{\ShareSelf}{\tbd{ShareSelf}}
\providecommand{\ShareUtttai}{\tbd{ShareUtttai}}
\providecommand{\SnapMinVsABSix}{\tbd{SnapMinVsABSix}}
\providecommand{\SoftFloor}{\tbd{SoftFloor}}
\providecommand{\SoftMargin}{\tbd{SoftMargin}}
\providecommand{\SoftMinVisits}{\tbd{SoftMinVisits}}
\providecommand{\SweepDepth}{\tbd{SweepDepth}}

\providecommand{\SweepDiffLow}{\tbd{SweepDiffLow}}
\providecommand{\SweepDiffLowCIHi}{\tbd{SweepDiffLowCIHi}}
\providecommand{\SweepDiffLowCILo}{\tbd{SweepDiffLowCILo}}

\providecommand{\SweepFinalLow}{\tbd{SweepFinalLow}}

\providecommand{\SweepLegacyLow}{\tbd{SweepLegacyLow}}

\providecommand{\TrainGames}{\tbd{TrainGames}}
\providecommand{\TrainHours}{\tbd{TrainHours}}
\providecommand{\TrainHoursRound}{\tbd{TrainHoursRound}}
\providecommand{\TrainIters}{\tbd{TrainIters}}
\providecommand{\TrainLeafBatch}{\tbd{TrainLeafBatch}}
\providecommand{\TrainSims}{\tbd{TrainSims}}
\providecommand{\UtttaiSims}{\tbd{UtttaiSims}}
\providecommand{\ValueLossEnd}{\tbd{ValueLossEnd}}
\providecommand{\ValueLossMid}{\tbd{ValueLossMid}}
\providecommand{\ValueLossMidIter}{\tbd{ValueLossMidIter}}
\providecommand{\ValueLossStart}{\tbd{ValueLossStart}}

\providecommand{\VerdictIterFive}{\tbd{VerdictIterFive}}
\providecommand{\VerdictLegacy}{\tbd{VerdictLegacy}}
\providecommand{\VerdictSweepReplay}{\tbd{VerdictSweepReplay}}
\providecommand{\VerdictUtttai}{\tbd{VerdictUtttai}}

\providecommand{\VsABSixCILo}{\tbd{VsABSixCILo}}

\providecommand{\VsABSixScore}{\tbd{VsABSixScore}}

\providecommand{\VsIterFiveScore}{\tbd{VsIterFiveScore}}

\providecommand{\VsLegacyCIHi}{\tbd{VsLegacyCIHi}}
\providecommand{\VsLegacyCILo}{\tbd{VsLegacyCILo}}

\providecommand{\VsLegacyMargin}{\tbd{VsLegacyMargin}}
\providecommand{\VsLegacyScore}{\tbd{VsLegacyScore}}
\providecommand{\VsLegacyWDL}{\tbd{VsLegacyWDL}}
\providecommand{\VsUtttaiCIHi}{\tbd{VsUtttaiCIHi}}
\providecommand{\VsUtttaiCILo}{\tbd{VsUtttaiCILo}}
\providecommand{\VsUtttaiHalfWidth}{\tbd{VsUtttaiHalfWidth}}
\providecommand{\VsUtttaiScore}{\tbd{VsUtttaiScore}}
\providecommand{\VsUtttaiWDL}{\tbd{VsUtttaiWDL}}
\providecommand{\WeightDecay}{\tbd{WeightDecay}}
}{}

\newcommand{\sys}{SuperZero\xspace}     
\newcommand{\net}{MMNet\xspace}         
\newcommand{\utttai}{uttt.ai\xspace}    
\newcommand{\Acts}{\ensuremath{\mathcal{A}}}   
\newcommand{\LegacyNote}{$\ddagger$ marks the legacy checkpoint. Its training differs from the
  fresh run in several settings at once (Table~\ref{tab:setup}).}
\newcommand{\tablenote}[1]{\par\vspace{3pt}\parbox{\linewidth}{\footnotesize #1}}

\usepackage[hidelinks]{hyperref}
\hypersetup{
  pdftitle={SuperZero: An AlphaZero Style Agent for Ultimate Tic-Tac-Toe},
  pdfauthor={Zamiul Rashid},
  pdfkeywords={Ultimate Tic-Tac-Toe, AlphaZero, Monte Carlo tree search, reinforcement learning}
}

\title{\sys: An AlphaZero Style Agent\\ for Ultimate Tic-Tac-Toe}
\author{
  \IEEEauthorblockN{Zamiul Rashid}
  \IEEEauthorblockA{Department of Computer Science and Engineering\\
  BRAC University\\
  \href{mailto:zamiul.rashid@g.bracu.ac.bd}{\texttt{zamiul.rashid@g.bracu.ac.bd}}}
}

\begin{document}
\bstctlcite{IEEEexample:BSTcontrol}
\maketitle
\begin{abstract}
AlphaZero style agents learn a board game from their own search, but training them is costly.
A small run also leaves few evaluation games, so its measured strength is uncertain.
We present \sys, an agent for Ultimate Tic-Tac-Toe that is trained from random weights on one workstation with one GPU.
Its network computes features at two scales, the cells and the nine local boards.
After pretraining on games of a search without a network, it trains against a fixed mix of opponents that includes the open source \utttai agent.
Lost games are searched a second time.
After \TrainHoursRound{} hours of online training, the final checkpoint scores at least \FixedMinScore\,\% against each of five search and heuristic baselines.
It is narrowly ahead of the last checkpoint of our earlier, repeatedly resumed training lineage with a score of \VsLegacyScore\,\%.
Its match against the \utttai agent, at unequal search budgets, is undetermined.
Each championship match has ten openings played from both seats, and repeating one evaluation changed two of ten results.
Finer rankings therefore need larger matches.
\end{abstract}

\section{Introduction}
\label{sec:intro}

Ultimate Tic-Tac-Toe is played on nine local boards that together form one macro board.
Each move marks a cell and also selects the local board in which the opponent must answer.
A move that is strong inside its local board can therefore hand the opponent a winning reply elsewhere.
The game has only 81 cells.
Even so, this coupling makes shallow search and simple heuristics unreliable.

AlphaZero learns such games without human examples \cite{silver2017alphazero}.
A network proposes moves and values, a tree search improves on them, and the network is trained on the search results.
The original systems ran on large accelerator clusters, and an open reimplementation documents a heavy engineering effort \cite{tian2019elf}.
Smaller projects exist for many games, including a public agent for Ultimate Tic-Tac-Toe \cite{nowaczynski2021utttai}.

A small run raises two practical questions.
The first is the complete recipe with its cost, from random weights to the final checkpoint.
The second is the uncertainty of the measured strength, because a short match against a few engines gives a wide interval.
Without that interval, a reader cannot tell a real gain from match noise.

\begin{figure*}[t]
\centering
\IfFileExists{figs/fig_overview.pdf}{\includegraphics[width=\textwidth]{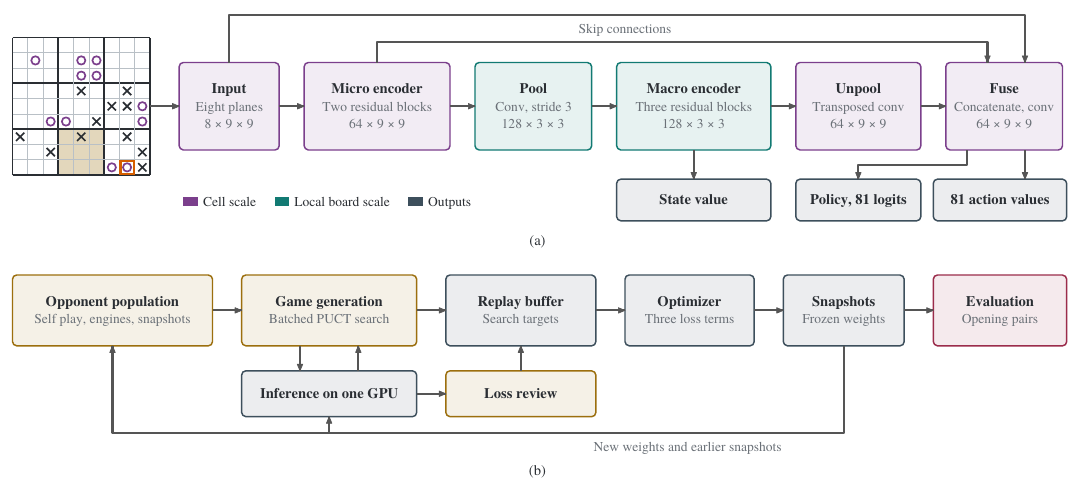}}{\phfig{6cm}{figs/fig\_overview.pdf from figs/make\_overview\_fig.py}}
\caption{\textbf{Overview of \sys:} (a) The network \net reads a position as eight planes.
It computes features for the cells, pools them to the nine local boards and returns to the cells.
The framed mark in the example position is the last move, and the shaded local board is the one it selects for the reply.
(b) The training loop.
Workers play games against the opponent population with a search that queries one copy of \net.
Loss review searches lost games again, and snapshots of the weights return as opponents.}
\label{fig:overview}
\end{figure*}

We address both questions with \sys, an agent for Ultimate Tic-Tac-Toe that trains on one workstation.
Fig.~\ref{fig:overview} gives an overview of its network and its training loop.
Its training opponents include the released network of the \utttai agent, so \sys does not learn from self play alone.
The paper makes four contributions.
\begin{itemize}
\item \textbf{Agent:} A complete agent that is trained from random weights in \TrainHoursRound{} hours of online training on one GPU.
\item \textbf{Network:} \net, a network with \NetParams{} parameters that reasons over cells and over local boards.
\item \textbf{Training Recipe:} A fixed mix of opponents and a loss review step that searches lost games a second time.
\item \textbf{Evaluation Protocol:} Matches on paired openings with intervals over opening pairs.
Each match receives a verdict of ahead, behind or undetermined, and one evaluation is run twice.
\end{itemize}

The experiments answer four research questions, defined in Section~\ref{sec:setup}.
They cover the strength of the final checkpoint, its growth during training, a comparison with an earlier lineage and the search budget.
The final checkpoint scores at least \FixedMinScore\,\% against each of five baselines that use no network.
It is narrowly ahead of the last checkpoint of our earlier lineage, which was trained in at least \LegacySegments{} segments.
The match against the \utttai agent ends at \VsUtttaiScore\,\% and is undetermined.
A repeat of one evaluation changed two of ten paired results, which limits how fine a ranking the matches support.

\section{Related Work}
\label{sec:related}

\textbf{Search and Self Play:} AlphaGo combined a policy network and a value network with tree search \cite{silver2016alphago}.
AlphaGo Zero removed the human games \cite{silver2017alphagozero}, and AlphaZero applied one algorithm to chess, shogi and Go \cite{silver2017alphazero}.
Their search rule descends from bandit based planning \cite{kocsis2006uct} and from bandits with a prior \cite{rosin2011puct}.
\sys adopts this loop and adds no new learning algorithm.
Alpha--beta search \cite{knuth1975alphabeta} is the classical alternative, and here it supplies training opponents and baselines.

\textbf{Training with Limited Compute:} ELF OpenGo is a large open reimplementation of AlphaZero, and its authors report the cost and the instabilities of training \cite{tian2019elf}.
PCZero improves data efficiency with a path consistency loss \cite{zhao2022pczero}.
Reanalyse computes fresh targets for stored positions with a newer network \cite{schrittwieser2021reanalyse}.
Our loss review step applies that idea only to games that the learner lost.

\textbf{Agents for the Game:} Bertholon et al.\ give a winning strategy for the first player in a variant where a won local board stays playable \cite{bertholon2020uttt}.
Their proof does not cover the variant studied here, in which a won local board is closed.
The \utttai agent of Nowaczy\'nski is an open source agent in the style of AlphaZero that plays in a browser \cite{nowaczynski2021utttai}.
We use its released network as a training opponent and as the strongest external reference.
OpenSpiel is a framework of games and algorithms \cite{lanctot2019openspiel}.
Its tree search with random rollouts is a weak baseline here.

\textbf{Network Components:} \net is built from residual blocks \cite{he2016resnet}, skip connections in the manner of U-Net \cite{ronneberger2015unet} and GroupNorm \cite{wu2018groupnorm}.
None of these parts is new.
The contribution of \net is their arrangement around the two scales of this game.

\section{Game and Notation}
\label{sec:game}

The board holds nine local boards arranged as a $3\times3$ macro board, and each local board has $3\times3$ cells.
Two players alternate, and a move marks one empty cell.
The position of that cell inside its local board selects the local board for the reply.
Fig.~\ref{fig:overview}(a) shows an example, in which the framed last move sends the opponent to the shaded local board.
A player who completes a line in a local board wins it, and a full local board without a line is drawn.
We study the \emph{closed} variant, in which a won or drawn local board accepts no further marks.
A player who is sent to a closed local board may move in any open one.
Three won local boards in a line of the macro board win the game.
The game is a draw when every local board is closed without such a line.

A state $s$ holds the 81 cell contents, the nine local board results, the player to move and the forced local board, if any.
Local boards and their cells are both numbered from zero to eight in reading order.
An action $a = 9b + c$ names cell $c$ of local board $b$, so every position shares one set of 81 actions.
The legal actions $\Acts(s)$ are the empty cells of the permitted open local boards.
A forced position thus offers at most nine legal actions, while the first move of a game may take any cell.
Outcomes are $+1$, $0$ and $-1$ for a win, a draw and a loss of the player to move.

\section{Method}
\label{sec:method}

\sys follows the AlphaZero loop of Fig.~\ref{fig:overview}(b).
This section describes its network, its search, its training targets and the two parts that shape its training games.

\subsection{Network}
\label{sec:net}

\net maps one position to move probabilities, one state value and one value per action.
The input describes the position from the side of the player to move, so one network serves both players.
It has 289 binary features.
Three features per cell mark an empty cell, a mark of the mover and a mark of the opponent.
Four features per local board mark an open board, a board won by either player and a drawn board.
Ten further features name the forced local board or a free choice.
The network arranges all features as eight $9\times9$ planes.
Three planes hold the cell features, and four planes repeat the status of each local board over its cells.
The last plane marks the forced local board, or the whole board for a free choice.

\begin{table}[t]
\centering\footnotesize
\caption{\textbf{Stages of \net:} Output shapes are given as channels by height by width.}
\label{tab:net}
\IfFileExists{generated/table_net.tex}{
\begin{tabular}{@{}lll@{}}
\toprule
Stage & Operation & Output \\
\midrule
Input & Eight feature planes & $8\times9\times9$ \\
Stem & Conv, GroupNorm, ReLU & $64\times9\times9$ \\
Micro & Two residual blocks & $64\times9\times9$ \\
Pool & Conv with stride 3 & $128\times3\times3$ \\
Macro & Three residual blocks & $128\times3\times3$ \\
Unpool & Transposed conv, stride 3 & $64\times9\times9$ \\
Fuse & Concatenation, then conv & $64\times9\times9$ \\
Policy head & $1\times1$ conv & 81 logits \\
Action value head & $1\times1$ conv, tanh & 81 values \\
State value head & Two linear layers, tanh & 1 value \\
\bottomrule
\end{tabular}
}{\tabletbd[3cm]{generated/table\_net.tex is missing, run the analysis script}}
\end{table}

Table~\ref{tab:net} lists the stages.
A stem and two residual blocks \cite{he2016resnet} compute features for the 81 cells.
A convolution with stride 3 then maps each local board to one position of a $3\times3$ grid.
Three residual blocks on this grid relate the nine local boards to each other.
A transposed convolution returns to the $9\times9$ grid.
The fuse stage concatenates this result with the cell features and the input planes, as the skip connections of U-Net do \cite{ronneberger2015unet}.
All normalization layers are GroupNorm \cite{wu2018groupnorm}, which behaves identically for one position and for a training batch.

The policy head and the action value head read the fused cell features and give one output per cell.
The state value head reads the nine board features directly.
This layout follows the board aware network of the \utttai agent \cite{nowaczynski2021utttai}.
\net differs from that network in its input features, its widths, its normalization and its value target.
It has \NetParams{} parameters.
We did not compare \net with a network that lacks the two scales, so its contribution to strength is untested.

\subsection{Search}
\label{sec:search}

Moves are chosen by a tree search that \net guides.
Each simulation descends from the root and selects, in state $s$, the action
\begin{equation}
a^\ast = \arg\max_{a\in\Acts(s)} \left[ Q(s,a) + c\,P(s,a)\,\frac{\sqrt{N(s)+1}}{1+N(s,a)} \right].
\label{eq:puct}
\end{equation}
Here $N$ counts visits, $Q$ is the mean value of an action, $P$ is its prior from \net and $c = \Cpuct$.
The leaf that a simulation reaches is evaluated by \net, and its value is backed up with alternating sign.
Eq.~\eqref{eq:puct} is the PUCT rule of AlphaZero \cite{rosin2011puct,silver2017alphazero}.

Four additions to this rule keep the search efficient.
Up to \TrainLeafBatch{} leaves are collected before one call of \net, and a virtual loss steers the simulations of a batch to different paths \cite{chaslot2008parallel}.
Terminal outcomes are propagated as exact values, so a proven line needs no further visits \cite{winands2008mctssolver}.
Once an action has \SoftMinVisits{} visits, its exploration term is scaled down when its value lies more than \SoftMargin{} below the best action.
The scale never falls below \SoftFloor.
The subtree below the chosen move is kept for the next turn.

During training, the priors at the root are mixed with Dirichlet noise \cite{silver2017alphagozero}.
The noise has concentration \DirAlpha{} and a weight of \DirMix\,\%.
The first \SampleMoves{} plies of a game are sampled from the visit counts, and later moves take the most visited action.

\subsection{Training Targets}
\label{sec:targets}

Each searched position of the learner gives three targets.
The policy target $\pi$ is the normalized visit count at the root.
Its value target $z$ is the final outcome of the game for the player to move.
The action value target $q_a$ is the mean backed up value of root action $a$, and the mask $m_a$ marks the visited actions.
With policy $p_\theta$, state value $v_\theta$ and action values $\hat q_\theta$, the loss of one position is
\begin{equation}
\mathcal{L} = -\sum_{a} \pi_a \log p_\theta(a\mid s) + (v_\theta - z)^2
 + \frac{\sum_a m_a (\hat q_{\theta,a} - q_a)^2}{\sum_a m_a}.
\label{eq:loss}
\end{equation}
The third term follows the action value learning of the \utttai agent and supervises only visited actions.
Normal play uses the policy and the state value, and the action value head acts as an auxiliary task.

Optimization uses AdamW \cite{loshchilov2019adamw} with weight decay $\WeightDecay$, a gradient norm limit of \GradClip{} and mixed precision.
Every sampled position is rotated or reflected at random, with its targets, into one of the eight symmetries of the board.

\subsection{Opponent Population}
\label{sec:population}

\begin{table}[t]
\centering\footnotesize
\caption{\textbf{Opponent population:} Games per hundred scheduled training games and the budget of each opponent.}
\label{tab:population}
\IfFileExists{generated/table_population.tex}{
\begin{tabular}{@{}lrl@{}}
\toprule
Opponent family & Games & Opponent budget \\
\midrule
Self play & 30 & 512 simulations \\
\utttai agent & 25 & 64 / 128 / 256 simulations \\
Alpha--beta search & 25 & Depth 4 to 8 \\
Earlier snapshots & 10 & 128 / 256 / 512 simulations \\
Best snapshot slot & 5 & 128 / 256 / 512 simulations \\
Tactical bot & 2 & Depth 2 \\
OpenSpiel MCTS & 1 & 128 to 1,024 simulations \\
Threat blocker & 1 & Depth 2 \\
Simple fixed policies & 1 & No search \\
\bottomrule
\end{tabular}
}{\tabletbd[3cm]{generated/table\_population.tex is missing, run the analysis script}}
\tablenote{The learner searches with \TrainSims{} simulations in every game. A budget with slashes or a range is drawn per game. Alpha--beta search is capped at \PopNodesLo{} to \PopNodesHi{} nodes.}
\end{table}

The learner does not train on self play alone.
Every hundred scheduled games follow the quotas of Table~\ref{tab:population}, and the schedule continues across iteration boundaries.
Self play records the positions of both sides, while a game against another opponent records only the positions of the learner.
Earlier snapshots of the same run enter the population as soon as they exist, and until then their games fall back to self play.
In this run, the slot for the best snapshot was also filled by earlier snapshots.

The remaining opponents are weak and add variety.
A tactical bot searches with alpha--beta to depth 2.
The threat blocker rejects moves that allow an immediate win of the game and prefers moves that create threats.
Simple fixed policies prefer the center, the corners or an immediate win of a board, with some random moves.

Over the whole run, self play supplied \ShareSelf\,\% of the games.
The \utttai agent and alpha--beta search supplied \ShareUtttai\,\% and \ShareAlphabeta\,\%, and earlier snapshots supplied \ShareHistory\,\%.
The quotas were fixed before the run, and no quota was tuned.
Their effect against pure self play was not measured.

\subsection{Loss Review}
\label{sec:review}

Loss review searches lost games a second time with a larger budget.
After the games of an iteration, it samples positions from the games that the learner lost.
A decisive self play game counts as a loss, because one of its two sides lost.
Each sampled position is searched again by the current network with \ReanSims{} simulations, four times the budget of game generation.
The new policy, the new action values and the game outcome enter the replay buffer as one additional row.

The original rows stay in the buffer.
Added rows are capped at \ReanFraction\,\% of the new positions.
Losses to opponents against which the running score of the learner is below 50\,\% are reviewed first.
A reviewed move is a \emph{suspected mistake} when another action exceeds its value by more than \ReanMargin.

Over the run, loss review added \ReviewRows{} rows to the replay buffer and flagged \ReviewSuspected{} of the reviewed moves as suspected mistakes.
In only \ReviewProven{} of these positions did exact values prove that the played move was worse.
At the end of the run, \ReviewShareEnd\,\% of the sampled training positions came from loss review.
The run has no arm without loss review, so the effect of this step on strength is untested.

\subsection{Implementation}
\label{sec:impl}

\textbf{Native Engine:} The rules, alpha--beta search and the tree search are written in C++ on bitboards and are called from Python.
A Python implementation of the same rules is the reference.
Tests compare both implementations on legal moves, transitions and outcomes.

\textbf{Game Generation:} Worker processes on the CPU own the games and the search trees.
One parent process holds the only copy of \net on the GPU, merges the leaf requests of all workers and answers them in batches.
The weights stay fixed while the games of an iteration run.
Loss review follows, and then \OptSteps{} optimizer steps with batches of \OptBatch{} positions.
The replay buffer keeps the latest \ReplaySize{} positions and is sampled uniformly.

\textbf{Checkpoints:} A full checkpoint stores the weights, the optimizer, the replay buffer, the random state and the position in the quota schedule.
A run therefore resumes without repeating or skipping an iteration.
Snapshots of the weights are saved every \SaveEvery{} iterations for use as opponents.
Every thousandth snapshot is kept for evaluation.

\section{Experimental Setup}
\label{sec:setup}

The experiments address four research questions.
RQ1 concerns the strength of the final checkpoint against fixed baselines and against the \utttai agent.
RQ2 concerns the growth of strength during the run.
RQ3 compares the final checkpoint with the last checkpoint of an earlier lineage.
RQ4 concerns the effect of a larger search budget at play time.

\subsection{Training Run}
\label{sec:run}

The run starts from random weights.
One version of the code is used throughout.
It runs on one workstation with an \HostCpu{} processor and one \HostGpu{} with \HostGpuMem\,GB of memory.
We call it the \emph{fresh run} and its last checkpoint the \emph{final checkpoint}.

\textbf{Pretraining:} A tree search without a network first played \PretrainGames{} games, about half of them against alpha--beta search at depths \PretrainDepthLo{} to \PretrainDepthHi.
Generating these games took about \PretrainGenMinutes{} minutes.
These games hold \PretrainPositionsAll{} positions with visit counts and outcomes.
\net was fitted to a random sample of \PretrainPositions{} positions for \PretrainEpochs{} epochs, which took \PretrainMinutes{} minutes.
The holdout consists of \PretrainHoldout\,\% of the games, so no game contributes positions to both sides of the split.
The policy loss on the holdout fell from \PreHoldPolicyFirst{} after the first epoch to \PreHoldPolicyLast{} after the last.

\textbf{Online Training:} The run then played \TrainIters{} iterations of \GamesPerIter{} games, a total of \TrainGames{} games, with \TrainSims{} simulations per move.
Training ran in two segments.
For a reason that its log does not record, the first segment ended after iteration \SegOneIters.
The second segment resumed from the full checkpoint.
The learning rate started at $\LrStart$ with a cosine decay planned to end at iteration \LrFirstHorizon.
From the rate reached at the resume, $\LrResume$, a new cosine decay ends at $\LrEnd$ in the last iteration.
With \SegOneWorkers{} workers, the first segment shared the GPU with unrelated jobs.
Its successor used \SegTwoWorkers{} workers on an idle GPU.

\begin{table}[t]
\centering\footnotesize
\caption{\textbf{Two training histories:} The fresh run of this paper and the earlier legacy lineage.}
\label{tab:setup}
\IfFileExists{generated/table_setup.tex}{
\begin{tabular}{@{}lll@{}}
\toprule
Property & Fresh run & Legacy lineage \\
\midrule
Pretraining games & 150,000 & Not recorded \\
Pretraining holdout & Whole games & Single positions \\
Pretraining epochs & 4 & 10 \\
Online iterations & 6,000 & 6,000 \\
Online games & 96,000 & 102,400 \\
Training segments & 2 & At least 6 \\
Loss review & All iterations & From iteration 5,138 \\
Final learning rate & $10^{-5}$ & $4.45\times10^{-5}$ \\
Search fix in training & All iterations & From iteration 4,786 \\
\bottomrule
\end{tabular}
}{\tabletbd[3cm]{generated/table\_setup.tex is missing, run the analysis script}}
\tablenote{Both histories use \net, the quotas of Table~\ref{tab:population} and the loss of Eq.~\eqref{eq:loss}. The search fix corrects an error in the batched search that affected early legacy training.}
\end{table}

\textbf{Legacy Lineage:} Before this run, the same code base had produced a network through a longer history, the \emph{legacy lineage}.
Table~\ref{tab:setup} lists how the two histories differ.
The legacy lineage was trained in at least \LegacySegments{} segments while the code changed.
It used loss review only in its last segment, and its early segments ran a batched search with an error that was fixed later.
That error could end a search early, because repeated backups of one proven leaf used up the simulation budget.
We call its last checkpoint the \emph{legacy checkpoint}.
A comparison of the two checkpoints compares two complete histories and isolates no single difference.

\subsection{Evaluations}
\label{sec:evals}

All evaluations use frozen checkpoints.
The championship and the sweep of the final checkpoint ran on the idle training machine after the run had ended.
Every network of ours searches with \EvalSims{} simulations per move and leaf batches of \EvalLeafBatch, unless a budget is stated.
In evaluation the search adds no noise and plays the most visited move.

\textbf{Championship:} A round robin of \NEntrants{} entrants with \GamesPerMatch{} games per pairing gives \ChampGames{} games.
The entrants are the final checkpoint, the five snapshots at iterations 1000 to 5000 and the legacy checkpoint.
The \utttai agent and five \emph{baselines} that use no network complete the pool.
This agent runs its own search code and its released network with \UtttaiSims{} simulations per move.
The baselines are alpha--beta search at depths 6 and 4, the tactical bot, the threat blocker and the tree search of OpenSpiel.
OpenSpiel searches with random rollouts and \OpenSpielSims{} simulations per decision.
Alpha--beta search is capped at \ABNodeCap{} nodes per move.
At its depth limit it scores a position by a hand written count of open lines on the local boards and the macro board.
The final checkpoint ran its network on the GPU and the six other checkpoints ran theirs on the CPU.
Each pairing draws its own openings from one base seed, and the whole championship took \ChampMinutes{} minutes.

\textbf{Budget Sweep:} The final checkpoint played alpha--beta search at depth \SweepDepth{} with \BudgetLow, \BudgetMid{} and \BudgetHigh{} simulations per move.
Each budget has \GamesPerMatch{} games on the same \PairsPerMatch{} opening pairs.
The legacy checkpoint played the same sweep on the same openings in a separate session.
Both sweeps ran the network on the GPU.

\textbf{Repeated Evaluation:} A second match of the legacy checkpoint against alpha--beta search at depth \SweepDepth{} exists from another machine.
It has \ReplayGames{} games with the network on the CPU, and its first \PairsPerMatch{} opening pairs equal those of the sweep.
These shared pairs measure how much a repeated evaluation of one checkpoint varies.

\textbf{Training Overlap:} Every opponent family of these evaluations also appears in training, at the same budget or at another one.
The results therefore describe play against known opponent families, and they do not measure transfer to unseen ones.

\subsection{Pairing and Statistics}
\label{sec:stats}

Each game starts from two random opening plies.
Every opening is played twice with the seats exchanged, and the two games form one \emph{opening pair}.
With $W$ wins, $D$ draws and $L$ losses, the score of a player is
\begin{equation}
S = \frac{W + D/2}{W + D + L},
\label{eq:score}
\end{equation}
reported in percent.

Intervals come from a percentile bootstrap over opening pairs \cite{efron1979bootstrap}.
The mean score of each pair is resampled with replacement \BootstrapResamples{} times, and the reported interval covers 95\,\% of the resampled means.
The two games of a pair are thus never treated as independent.
A match of \GamesPerMatch{} games has only \PairsPerMatch{} pairs, so its interval is wide.

Every match receives one of three verdicts.
A player is \emph{ahead} when the interval of its score lies strictly above 50\,\% and \emph{behind} when it lies strictly below.
The match is \emph{undetermined} otherwise, which is no claim that the two players are equal.
For two checkpoints on shared openings, the difference per pair is resampled, and the same verdicts refer to zero.
The intervals are not corrected for the number of matches.

Elo ratings are fitted to all games of a pool with a Bradley--Terry model that includes draws \cite{hunter2004mm}.
The fit uses a Gaussian prior with a standard deviation of \EloPriorSd{} points.
Rating intervals come from the curvature of the fitted likelihood.
All ratings are then shifted so that alpha--beta search at depth 4 sits at \EloAnchor, which is why this anchor keeps an interval.
A rating describes one pool with its budgets and openings.
It does not transfer to another pool.

\section{Results}
\label{sec:results}

\subsection{Training Dynamics and Cost}
\label{sec:dynamics}

\begin{figure}[t]
\centering
\IfFileExists{figs/fig_training.pdf}{\includegraphics[width=\linewidth]{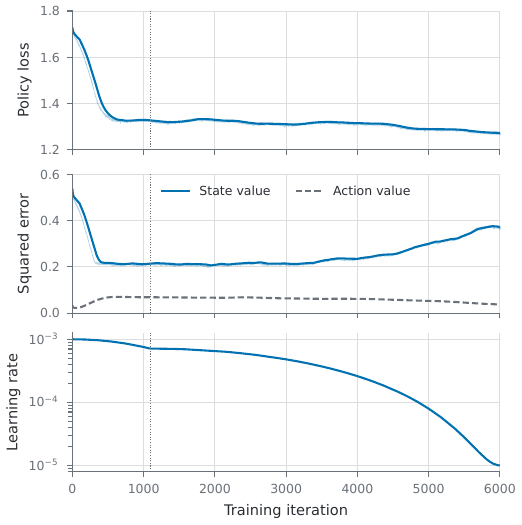}}{\phfig{8cm}{figs/fig\_training.pdf from figs/make\_plots\_fig.py}}
\caption{\textbf{Training dynamics of the fresh run:} The top panel shows the policy loss.
The middle panel shows the squared error of the state value and of the action values.
The bottom panel shows the learning rate.
Bold lines are trailing means over 100 iterations, and thin lines are values per iteration.
The dotted vertical line marks the resume.}
\label{fig:training}
\end{figure}

The online run took \TrainHours\,h on the one GPU.
Its first segment needed \SegOneHours\,h for \SegOneIters{} iterations, and the second needed \SegTwoHours\,h for the rest.
A median iteration lasted \SegOneMedianSec\,s in the first segment and \SegTwoMedianSec\,s in the second.
In the second segment, game generation took a median of \SegTwoPlaySec\,s, loss review \SegTwoReviewSec\,s and optimization \SegTwoOptSec\,s.
Optimization runs only on the GPU and took \SegOneOptSec\,s per iteration in the first segment.
This points to the shared GPU as the main cause of the slow first segment, although the worker count also differed.
At the pace of the second segment, the whole run would take about \IdleRunHours\,h.

During training, the policy loss falls fast and then slowly (Fig.~\ref{fig:training}).
Its mean over 100 iterations drops from \PolicyLossStart{} at the start to \PolicyLossEnd{} at the end.
The state value error behaves differently.
It falls from \ValueLossStart{} to \ValueLossMid{} by iteration \ValueLossMidIter{} and then rises to \ValueLossEnd{} while the learning rate decays.
The rise coincides with the strongest checkpoint of the run, so the matches show no loss of strength.
One possible reading is that later opponents and reviewed positions have outcomes that are harder to predict.
The logs cannot confirm this reading, because the run recorded no fixed set of held out positions.

\subsection{Strength of the Final Checkpoint}
\label{sec:strength}

\begin{table*}[t]
\centering\footnotesize
\caption{\textbf{Championship of \NEntrants{} entrants:} Ratings and scores over all games of each entrant, and the result of the final checkpoint against each entrant.}
\label{tab:champ}
\IfFileExists{generated/table_championship.tex}{
\begin{tabular}{@{}rlrrcrcrc@{}}
\toprule
 & & \multicolumn{4}{c}{All games of the entrant} & \multicolumn{3}{c}{Final checkpoint against the entrant} \\
\cmidrule(lr){3-6}\cmidrule(l){7-9}
Rank & Entrant & Elo $\uparrow$ & $\pm$ & W--D--L & Score $\uparrow$ & W--D--L & Score & 95\,\% interval \\
\midrule
1 & \sys, final checkpoint & \textbf{2489} & 73 & 168--57--15 & \textbf{81.9} & -- & -- & -- \\
2 & \utttai agent & 2385 & 69 & 140--76--24 & 74.2 & 6--10--4 & 55.0 & [35.0, 75.0] \\
3 & Legacy checkpoint$^{\ddagger}$ & 2382 & 69 & 148--59--33 & 74.0 & 9--9--2 & 67.5 & [52.5, 82.5] \\
4 & \sys, iteration 4000 & 2329 & 68 & 142--51--47 & 69.8 & 10--8--2 & 70.0 & [55.0, 82.5] \\
5 & \sys, iteration 5000 & 2321 & 68 & 138--56--46 & 69.2 & 7--11--2 & 62.5 & [47.5, 77.5] \\
6 & \sys, iteration 3000 & 2306 & 68 & 137--52--51 & 67.9 & 12--6--2 & 75.0 & [60.0, 87.5] \\
7 & \sys, iteration 2000 & 2251 & 68 & 127--51--62 & 63.5 & 14--6--0 & 85.0 & [72.5, 97.5] \\
8 & \sys, iteration 1000 & 2186 & 69 & 115--51--74 & 58.5 & 13--5--2 & 77.5 & [62.5, 92.5] \\
\addlinespace[1.5pt]
9 & Alpha--beta, depth 6 & 1772 & 85 & 73--22--145 & 35.0 & 17--2--1 & 90.0 & [77.5, 100.0] \\
10 & Alpha--beta, depth 4 & 1500 & 98 & 43--29--168 & 24.0 & 20--0--0 & 100.0 & [100.0, 100.0] \\
11 & Tactical bot & 1307 & 106 & 27--24--189 & 16.3 & 20--0--0 & 100.0 & [100.0, 100.0] \\
12 & OpenSpiel MCTS & 1110 & 118 & 13--16--211 & 8.8 & 20--0--0 & 100.0 & [100.0, 100.0] \\
13 & Threat blocker & 1062 & 122 & 7--20--213 & 7.1 & 20--0--0 & 100.0 & [100.0, 100.0] \\
\bottomrule
\end{tabular}
}{\tabletbd[5cm]{generated/table\_championship.tex is missing, run the analysis script}}
\tablenote{W--D--L counts wins, draws and losses, and scores are in percent. The column headed $\pm$ is the 95\,\% half width of the Elo rating. Intervals are bootstrap intervals over the \PairsPerMatch{} opening pairs of a match, and a match of \GamesPerMatch{} wins has an interval of zero width, a property of resampling and no certainty. Bold marks the best value of the Elo column and of the first score column. A dash marks the pairing of the final checkpoint with itself. \LegacyNote{} The final checkpoint ran its network on the GPU, the other checkpoints on the CPU.}
\end{table*}

The final checkpoint is ahead of each of the five baselines (RQ1).
Table~\ref{tab:champ} lists its \GamesPerMatch{} games against each entrant of the championship, and Table~\ref{tab:cross} lists all pairings.
It wins all games against \FixedPerfect{} of the five baselines and scores \VsABSixScore\,\% against alpha--beta search at depth 6.
Among these five matches, the lowest interval starts at \VsABSixCILo\,\%.
The snapshots from iteration 2000 on also score at least \SnapMinVsABSix\,\% against alpha--beta search at depth 6.
The baselines therefore do not separate the later snapshots from the final checkpoint.

The match against the \utttai agent is \VerdictUtttai.
The final checkpoint scores \VsUtttaiScore\,\% with \VsUtttaiWDL{} in wins, draws and losses.
Its interval runs from \VsUtttaiCILo\,\% to \VsUtttaiCIHi\,\%, about \VsUtttaiHalfWidth{} points to either side.
A match of this size therefore detects only an advantage larger than that half width.
The \utttai agent searched with \UtttaiSims{} simulations per move against \EvalSims{} for the final checkpoint.
The match is therefore no comparison at equal simulations or at equal time.

In the pool as a whole, the final checkpoint ranks first with an Elo rating of \EloFinal{} and the fewest losses.
The \utttai agent follows at \EloUtttai{} and the legacy checkpoint at \EloLegacy, and the three intervals overlap.
Most of the gap of \EloGapUtttai{} points comes from games against the five earlier snapshots.
Against these snapshots the final checkpoint scores \OwnFinalScore\,\%, the \utttai agent \OwnUtttaiScore\,\% and the legacy checkpoint \OwnLegacyScore\,\%.
Against the five fixed baselines the same three entrants score \FixedFinalScore\,\%, \FixedUtttaiScore\,\% and \FixedLegacyScore\,\%.
The snapshots were training opponents of the final checkpoint, so the rating favors it.
The direct matches are the stronger evidence.
Over all games of the championship, the first player won \FirstWinShare\,\% and the second player \SecondWinShare\,\%.
The remaining \DrawShare\,\% were drawn.

\subsection{Progress over Training}
\label{sec:progress}

\begin{figure}[t]
\centering
\IfFileExists{figs/fig_elo.pdf}{\includegraphics[width=\linewidth]{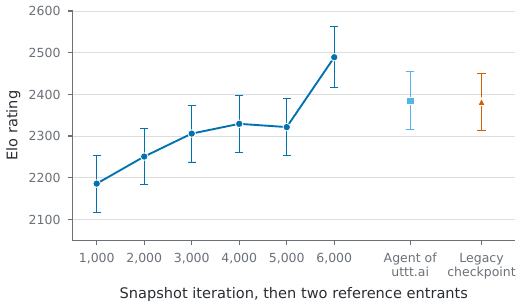}}{\phfig{4.5cm}{figs/fig\_elo.pdf from figs/make\_plots\_fig.py}}
\caption{\textbf{Elo rating over training:} Snapshots of the fresh run and two reference entrants, all rated in the championship of Table~\ref{tab:champ}.
Bars are 95\,\% intervals of the rating.}
\label{fig:elo}
\end{figure}

The Elo rating rises over training, and only its last step exceeds the rating intervals (RQ2).
The rating grows from \EloIterOne{} at iteration 1000 to \EloIterThree{} at iteration 3000 (Fig.~\ref{fig:elo}).
Between iterations 3000 and 5000, the snapshots lie within \EloPlateauSpread{} points of each other.
Up to iteration 5000, the intervals of neighboring snapshots overlap.
The last thousand iterations add \EloStepLast{} points while the learning rate falls to its final value.
The interval of the final checkpoint lies above the interval of every earlier snapshot.

A direct match does not confirm this last step.
The final checkpoint scores \VsIterFiveScore\,\% against the snapshot at iteration 5000, and the verdict is \VerdictIterFive.
Each snapshot also trained against its predecessors, which favors the later ones in such a pool.
The pool holds no entrant from before online training, so the gain of the first thousand iterations is not measured.
A single run cannot show whether the low learning rate caused the last step.

\subsection{Comparison with the Legacy Checkpoint}
\label{sec:legacy}

\begin{table}[t]
\centering\footnotesize
\caption{\textbf{Budget sweep against alpha--beta search at depth \SweepDepth:} Scores of the final and the legacy checkpoint in percent, with 95\,\% intervals.}
\label{tab:sweep}
\IfFileExists{generated/table_sweep.tex}{
\begin{tabular}{@{}r@{\hspace{6pt}}c@{\hspace{6pt}}c@{\hspace{6pt}}c@{}}
\toprule
Simulations & Final & Legacy$^{\ddagger}$ & Difference \\
\midrule
512 & 85.0 [72.5, 95.0] & 67.5 [52.5, 82.5] & +17.5 [+2.5, +32.5] \\
1,024 & 85.0 [77.5, 92.5] & 90.0 [80.0, 100.0] & $-$5.0 [$-$17.5, +10.0] \\
2,000 & 85.0 [75.0, 95.0] & 90.0 [82.5, 97.5] & $-$5.0 [$-$15.0, 0.0] \\
\bottomrule
\end{tabular}
}{\tabletbd[2cm]{generated/table\_sweep.tex is missing, run the analysis script}}
\tablenote{Final and Legacy name the two checkpoints, and simulations are per move of the checkpoint. Each cell has \GamesPerMatch{} games on the same \PairsPerMatch{} opening pairs. The difference is the final checkpoint minus the legacy checkpoint, resampled per opening pair. \LegacyNote{} The two sweeps ran in separate sessions. The first legacy cell equals a value of Table~\ref{tab:champ} by coincidence.}
\end{table}

The final checkpoint is \VerdictLegacy{} of the legacy checkpoint in their direct match (RQ3).
It scores \VsLegacyScore\,\% with \VsLegacyWDL{} in wins, draws and losses.
The interval runs from \VsLegacyCILo\,\% to \VsLegacyCIHi\,\% and excludes an even match by \VsLegacyMargin{} points.
This margin is narrow and is not corrected for the number of matches.
Both networks searched with the same budget in the same session.
The final checkpoint ran on the GPU and the legacy checkpoint on the CPU, a difference that can change single games, as shown below.
The legacy lineage scheduled \LegacyGamesFull{} online games against \TrainGames{} in the fresh run, so the result does not come from longer training.
Table~\ref{tab:setup} names the settings that differ, and this match cannot attribute the result to any one of them.

Against alpha--beta search at depth \SweepDepth, the picture is less clear.
With \BudgetLow{} simulations the final checkpoint scores \SweepFinalLow\,\% and the legacy checkpoint \SweepLegacyLow\,\% on the same openings (Table~\ref{tab:sweep}).
The paired difference is \SweepDiffLow{} points with an interval from \SweepDiffLowCILo{} to \SweepDiffLowCIHi.
The repeated evaluation weakens this result.
On the same \PairsPerMatch{} opening pairs, the legacy checkpoint scored \ReplayFirstTen\,\% in the second match, and \ReplayPairsChanged{} pairs changed their result.
Against that second match, the paired difference is \ReplayDiff{} points with an interval from \ReplayDiffCILo{} to \ReplayDiffCIHi.
The verdict for this contrast is therefore \VerdictSweepReplay.
Over all \ReplayGames{} games of the second match, the legacy checkpoint scored \ReplayScore\,\%.

The two evaluations of the legacy checkpoint differ in machine and in the device of the network.
Small numerical differences can change which line the search prefers, and a game then takes another course.
Results from \PairsPerMatch{} opening pairs carry this variation.

\subsection{Search Budget at Play Time}
\label{sec:budget}

The score of the final checkpoint is the same at all three budgets of this sweep (RQ4).
It scores \SweepFinalLow\,\% at each budget (Table~\ref{tab:sweep}).
The paired gain from \BudgetLow{} to \BudgetMid{} simulations is \BudgetFinalGain{} points, with an interval from \BudgetFinalGainCILo{} to \BudgetFinalGainCIHi.
The effect of the budget is therefore undetermined for the final checkpoint.
This score may be a ceiling set by the opponent and the openings, which \PairsPerMatch{} pairs cannot resolve.

Over the same step, the legacy checkpoint gains \BudgetLegacyGain{} points, with an interval from \BudgetLegacyGainCILo{} to \BudgetLegacyGainCIHi.
Part of this gain may be the evaluation variation of Section~\ref{sec:legacy}, since its second match already scored higher at \BudgetLow{} simulations.
At \BudgetMid{} and \BudgetHigh{} simulations the two checkpoints are not separated.
The sweep fixes simulations and depth and is no comparison at equal time.

\begin{table*}[t]
\centering\footnotesize
\caption{\textbf{All pairings of the championship:} Score of the row entrant against the column entrant in percent, over \GamesPerMatch{} games.}
\label{tab:cross}
\IfFileExists{generated/table_cross.tex}{
\begin{tabular}{@{}rlrrrrrrrrrrrrr@{}}
\toprule
Rank & Entrant & 1 & 2 & 3 & 4 & 5 & 6 & 7 & 8 & 9 & 10 & 11 & 12 & 13 \\
\midrule
1 & \sys, final checkpoint & -- & 55.0 & 67.5 & 70.0 & 62.5 & 75.0 & 85.0 & 77.5 & 90.0 & 100.0 & 100.0 & 100.0 & 100.0 \\
2 & \utttai agent & 45.0 & -- & 50.0 & 52.5 & 62.5 & 60.0 & 57.5 & 70.0 & 97.5 & 97.5 & 97.5 & 100.0 & 100.0 \\
3 & Legacy checkpoint & 32.5 & 50.0 & -- & 45.0 & 62.5 & 50.0 & 82.5 & 67.5 & 97.5 & 100.0 & 100.0 & 100.0 & 100.0 \\
4 & \sys, iteration 4000 & 30.0 & 47.5 & 55.0 & -- & 55.0 & 47.5 & 52.5 & 62.5 & 92.5 & 95.0 & 100.0 & 100.0 & 100.0 \\
5 & \sys, iteration 5000 & 37.5 & 37.5 & 37.5 & 45.0 & -- & 52.5 & 62.5 & 70.0 & 92.5 & 97.5 & 100.0 & 97.5 & 100.0 \\
6 & \sys, iteration 3000 & 25.0 & 40.0 & 50.0 & 52.5 & 47.5 & -- & 50.0 & 62.5 & 87.5 & 100.0 & 100.0 & 100.0 & 100.0 \\
7 & \sys, iteration 2000 & 15.0 & 42.5 & 17.5 & 47.5 & 37.5 & 50.0 & -- & 62.5 & 90.0 & 100.0 & 100.0 & 100.0 & 100.0 \\
8 & \sys, iteration 1000 & 22.5 & 30.0 & 32.5 & 37.5 & 30.0 & 37.5 & 37.5 & -- & 85.0 & 90.0 & 100.0 & 100.0 & 100.0 \\
9 & Alpha--beta, depth 6 & 10.0 & 2.5 & 2.5 & 7.5 & 7.5 & 12.5 & 10.0 & 15.0 & -- & 75.0 & 85.0 & 92.5 & 100.0 \\
10 & Alpha--beta, depth 4 & 0.0 & 2.5 & 0.0 & 5.0 & 2.5 & 0.0 & 0.0 & 10.0 & 25.0 & -- & 75.0 & 85.0 & 82.5 \\
11 & Tactical bot & 0.0 & 2.5 & 0.0 & 0.0 & 0.0 & 0.0 & 0.0 & 0.0 & 15.0 & 25.0 & -- & 75.0 & 77.5 \\
12 & OpenSpiel MCTS & 0.0 & 0.0 & 0.0 & 0.0 & 2.5 & 0.0 & 0.0 & 0.0 & 7.5 & 15.0 & 25.0 & -- & 55.0 \\
13 & Threat blocker & 0.0 & 0.0 & 0.0 & 0.0 & 0.0 & 0.0 & 0.0 & 0.0 & 0.0 & 17.5 & 22.5 & 45.0 & -- \\
\bottomrule
\end{tabular}
}{\tabletbd[5cm]{generated/table\_cross.tex is missing, run the analysis script}}
\tablenote{Column numbers are the ranks of the entrants in Table~\ref{tab:champ}. A dash marks the diagonal. The legacy checkpoint is the entrant of rank 3, and its training differs from the fresh run in several settings at once (Table~\ref{tab:setup}).}
\end{table*}

\section{Limitations}
\label{sec:limits}

\textbf{One Run per History:} Each of the two histories was trained once.
The variation between seeds is unknown and may be as large as the difference between the two checkpoints.
A second seed of the fresh run would cost about \IdleRunHours{} hours of online training on an idle GPU of the same type.

\textbf{Small Matches:} A match of the championship has \PairsPerMatch{} opening pairs, and its interval spans \IntervalWidthMin{} to \IntervalWidthMax{} points unless every game is won.
A repeated evaluation changed \ReplayPairsChanged{} of \PairsPerMatch{} paired results.
The order of the snapshots at iterations 3000 to 5000 lies inside this noise.
Larger matches on one device, each run twice, would settle the three undetermined contrasts.

\textbf{Known Opponents:} Training already includes the \utttai agent, alpha--beta search, OpenSpiel and the snapshots of the run.
A quarter of the training games are played against the released network of the \utttai agent, so \sys is not trained by self play alone.
No result here measures play against an opponent family that the learner never met.

\textbf{Unequal Compute:} The entrants differ in algorithm and budget, and no match equalizes time or operations.
Simulations of \sys, simulations of the \utttai agent and rollouts of OpenSpiel are not the same unit.
No match against the \utttai agent at equal simulations exists.

\textbf{No Ablations:} We did not isolate the effects of \net, the opponent quotas, loss review, the action value loss and the schedule.
The comparison with the legacy checkpoint changes several of these settings at once.

\textbf{Value Loss:} The rise of the state value error in the second half of the run is unexplained.
A fixed set of held out positions, scored at every snapshot, would settle the question.

\textbf{Records:} No record explains the stop after iteration \SegOneIters.
The pretraining data of the legacy lineage is not documented, and the metrics of some of its segments are not preserved.

\textbf{Scope:} The study covers one variant of one game, one network size and one training budget.

\section{Conclusion}
\label{sec:conclusion}

One recipe, run once from random weights on one workstation, trained an agent that is ahead of five baselines without a network.
The final checkpoint of \sys is also narrowly ahead of the legacy checkpoint in their direct match.
In this project, a fresh run with one resume thus did no worse than a lineage that was resumed and changed many times.
This observation rests on one run per history and on a match of \GamesPerMatch{} games, and it is no general rule.

The match against the \utttai agent is undetermined.
So is the difference between the two checkpoints against alpha--beta search at depth \SweepDepth.
A repeated evaluation moved the score of one checkpoint by \ReplayShift{} points on identical openings.
Matches of \PairsPerMatch{} opening pairs thus separate an agent from clearly weaker opponents and do not rank agents of similar strength.
Further seeds, larger matches on openings held out from development and ablations of single components are the next steps.

\section*{Code and Data}

Every number in this paper is computed by a script from the saved records of the runs.
These records hold the training logs, the manifest of each evaluation and one row per evaluation game with its opening, its seats and its outcome.
The source code of \sys, the records and the scripts are kept in one repository, and a public release is planned.
The vendored code of the \utttai agent keeps its Apache 2.0 license.

\section*{Use of AI Tools}

AI coding and writing assistants were used to implement parts of the software, to operate and monitor the runs and to draft and revise this manuscript.
All reported numbers are produced by scripts from the saved records, and the author is responsible for the content.

\bibliographystyle{IEEEtran}
\bibliography{refs}

\end{document}